\makeatletter
\newcommand{\linebreakand}{%
  \end{@IEEEauthorhalign}
  \hfill\mbox{}\par
  \mbox{}\hfill\begin{@IEEEauthorhalign}
}
\makeatother

\documentclass[conference]{IEEEtran}
\IEEEoverridecommandlockouts
\usepackage{cite}
\usepackage{amsmath,amssymb,amsfonts}
\usepackage{algorithmic}
\usepackage{graphicx}
\usepackage{textcomp}
\usepackage{xcolor}
\usepackage{url}
\usepackage{hyperref}
\usepackage{booktabs}
\usepackage{multirow}
\usepackage{array}
\usepackage{subcaption}

\def\BibTeX{{\rm B\kern-.05em{\sc i\kern-.025em b}\kern-.08em
    T\kern-.1667em\lower.7ex\hbox{E}\kern-.125emX}}

\newcommand{\fantasyvln}{FantasyVLN}

\begin{document}

\title{Reactive Control for Discrete Action\\ Vision-Language Navigation: Bridging\\ CoT-VLN Planners and Safe Execution\\
\thanks{Project page: \url{https://we-navigate.github.io/reactive-vln/}}
}

\author{
    \IEEEauthorblockN{Lakmina Gamage}
    \IEEEauthorblockA{\textit{Department of Information Technology} \\
    \textit{University of Moratuwa}\\
    Colombo, Sri Lanka \\
    gamagelpg.21@itfac.mrt.ac.lk\\
    \href{https://orcid.org/0009-0008-8061-9300}{ORCID: 0009-0008-8061-9300}}
    \and
    \IEEEauthorblockN{Vishwani Geeganage}
    \IEEEauthorblockA{\textit{Department of Information Technology} \\
    \textit{University of Moratuwa}\\
    Colombo, Sri Lanka \\
    bhagyalgv.21@itfac.mrt.ac.lk\\
    \href{https://orcid.org/0009-0004-4925-5589}{ORCID: 0009-0004-4925-5589}}
    \linebreakand
    \IEEEauthorblockN{B.H. Sudantha}
    \IEEEauthorblockA{\textit{Department of Information Technology} \\
    \textit{University of Moratuwa}\\
    Colombo, Sri Lanka \\
    bh.sudantha@itfac.mrt.ac.lk\\
    \href{https://orcid.org/0000-0001-9121-3383}{ORCID: 0000-0001-9121-3383}}
    \and
    \IEEEauthorblockN{Chinthaka Premachandra}
    \IEEEauthorblockA{\textit{Graduate School of Engineering and Science} \\
    \textit{Shibaura Institute of Technology}\\
    Tokyo, Japan \\
    chintaka@shibaura-it.ac.jp\\
    \href{https://orcid.org/0000-0002-5775-5047}{ORCID: 0000-0002-5775-5047}}
    
}

\maketitle
\begin{abstract}
Discrete vision-language navigation systems face a critical planning-execution 
gap as planners predict action chunks while agents execute commands step-by-step, 
unable to respond to obstacles appearing during execution. This problem is 
amplified in modern Chain-of-Thought Vision-Language Navigation (VLN)  systems where inference takes several 
seconds. We address this with a hierarchical architecture that inserts 
a learned low-level controller between a frozen Vision-Language Model (VLM) planner (FantasyVLN) and 
the Habitat simulator. The controller operates at every action step, receiving 
depth observations and VLM commands, deciding whether to execute, override, or 
hold position. Our compact CNN policy (144K parameters) trains with Proximal Policy Optimisation (PPO) using 
offline replay that pre-records VLM sequences, eliminating inference overhead 
for single-GPU training. The reward combines intent-following, intent-miss 
penalty, collision penalty, and proximity shaping. On Habitat Matterport 3D (HM3D) minival across 
100 episodes, our controller achieves 22\% collision-free navigation with 99\% 
task completion and 86.6\% VLM intent rate, versus 6\% collision-free and 
100\% stop rate for raw VLM execution. Ablation study confirms both collision 
penalty and proximity shaping reward terms are essential. Removing collision 
penalty increases collisions 96-fold while removing proximity shaping produces 
over-conservative behavior refusing 71\% of forward commands. Our modular 
design provides per-step reactive safety for any discrete VLN planner.
\end{abstract}


\section{Introduction}
\label{sec:intro}

Vision-Language Navigation (VLN) requires an agent to interpret natural
language instructions and navigate 3D environments using visual
perception~\cite{anderson2018vln,krantz2020vlnce}. Recent vision-language
models use Chain of Thought (CoT) reasoning to break down navigation
instructions into sequence of actions~\cite{lin2025navcot,zhou2024navgpt2,wang2025auxthink}.
\fantasyvln{}~\cite{zuo2026fantasyvln}, the current state of the art on
LH-VLN~\cite{song2025lhvln}, predicts five discrete actions per inference
call based on RGB observations and instruction context.

Despite strong planning performance, these systems have a structural gap
between planning and execution. The planner runs every few seconds and outputs
action chunks, while the agent executes those actions step by step in the
environment. Between planner calls, the agent cannot respond to dynamic obstacles, it
blindly executes buffered commands until the chunk is exhausted. The planner's
view becomes stale by the time the final action is executed.

This creates two failure modes. First, the planner cannot see obstacles that appear during the execution and it cannot avoid those obstacles and there is not any mechanism to
intercept the buffered command. Second, if a chunk ends without resolving a
blocked path, the next chunk must recover from a degraded state.

We address this failures with a hierarchical architecture that adds a learned low level
controller between the frozen VLM planner and simulator. The controller
operates at every action step, receiving current depth observations alongside the
VLM's command. Decide whether to execute the command, substitute a safer
action, or hold position, giving a per step reactive capability without
modifying the planner.

The controller is a compact CNN based policy (144K parameters) trained with
Proximal Policy Optimization (PPO)~\cite{schulman2017ppo} on previously recorded VLM command sequences. Recording
rollouts once and replaying during training helps to eliminate VLM inference overhead,
making single GPU training feasible. The reward combines intent following
(honouring planner commands), collision penalty (avoiding contact), and
proximity shaping (anticipatory caution). Our work introduces,

\begin{itemize}
    \item \textbf{A learned reactive controller for discrete action VLN.}
    We define a PPO based low level controller that provides 
    decisions based on depth measures per step within VLM action chunks, without modifying
    the frozen planner.

    \item \textbf{An offline replay training method.}
    VLM sequences are recorded and replayed during RL training, while decoupling
    controller learning from VLM inference. We also present an ablation study on the importance of each reward term and rewards' contribution for the final policy.

    \item \textbf{Closed loop evaluation on HM3D minival.}
    This work evaluates the full system on 100 episodes across ten scenes. The PPO
    controller achieves 22\% collision-free episodes with 99\%
    task-completion and 86.6\% VLM intent rate, compared to 66\% collision-free and 29\% completion for
    a scripted baseline. The scripted baseline's higher collision-free rate is not a mark of superior navigation. It is achieved by overriding 72.5\% of VLM commands, reducing agent mobility to the point where goal-directed navigation collapses, yielding a 71\% task failure rate.
\end{itemize}

Section~\ref{sec:related} surveys related work. Section~\ref{sec:method}
presents our architecture. Section~\ref{sec:experiments} reports results and discusses limitations. The
Section~\ref{sec:conclusion} concludes the work.
\section{Related Work}
\label{sec:related}

\subsection{Vision-Language Navigation}
The Vision-Language Navigation task was formulated by Anderson et al.~\cite{anderson2018vln} on the
R2R benchmark, where an agent navigates discrete navigation graphs following free-form instructions. VLN-CE~\cite{krantz2020vlnce} extended this to continuous
environments. The LH-VLN benchmark~\cite{song2025lhvln} raises VLN-CE difficulty by
requiring multi-stage instructions across room-scale scenes.

Modern VLN approaches use large vision-language models.
NavCoT~\cite{lin2025navcot} and NavGPT-2~\cite{zhou2024navgpt2} introduce
Chain-of-Thought reasoning for instruction decomposition, while
Aux-Think~\cite{wang2025auxthink} applies CoT supervision during training only
to preserve inference speed. \fantasyvln{}~\cite{zuo2026fantasyvln}, the
system we build on, integrates textual, visual, and multimodal CoT reasoning
built on Qwen2.5-VL~\cite{qwen2.5vl} and achieves state-of-the-art on LH-VLN
by predicting five discrete actions per inference call. While these methods excel at high-level planning, they operate under the assumption of perfect action execution. None of these works
addresses the planning-execution gap when discrete action chunks are executed
in a live environment where obstacles may appear between planner invocations.

Early VLN systems relied on imitation learning from expert demonstrations, requiring large amounts of human navigation data. Speaker-Follower~\cite{fried2018speaker} introduced data augmentation through synthetic instruction generation. More recent approaches leverage reinforcement learning to improve navigation policies beyond supervised imitation, though most focus on goal-reaching rather than collision avoidance during execution.

\subsection{Hierarchical Navigation Architectures}
Hierarchical navigation with separate high-level planners and low-level
controllers is common in robotics~\cite{qiao2024hierarchical}. Learned reactive controllers using depth or
LiDAR have been proposed for point-goal
navigation~\cite{xu2023benchmark}. Classical approaches such as Dynamic Window Approach~\cite{fox1997dwa} 
handle obstacle avoidance independently of the global plan.

In embodied AI, hierarchical decomposition has proven effective for long-horizon tasks. Feudal networks and option frameworks separate temporal abstraction levels, allowing high-level policies to focus on strategic decisions while low-level controllers handle motor primitives. Our approach differs by maintaining a frozen high-level VLM planner while learning only the reactive controller, preserving the strong reasoning capabilities of pretrained vision-language models.

NaVILA~\cite{cheng2024navila} is the most architecturally related prior
work. NaVILA~\cite{cheng2024navila} couples a VLM planner with a low-level locomotion controller for legged robots, where the VLM issues continuous waypoint commands and the controller executes gait patterns without overriding the plan. Our work differs from NaVILA along three dimensions. (1) Controller purpose - We handle reactive obstacle avoidance by overriding unsafe commands based on depth, not locomotion. (2) Planner output - FantasyVLN produces discrete action tokens requiring binary safety decisions, not continuous waypoints. (3) Training - Our controller trains offline on pre-recorded VLM sequences to avoid prohibitive live VLM inference costs (3-5s per call), not online with motion capture.

\subsection{Reactive Control with Learned Policies}
Prior work on learned reactive controllers focuses on point-goal settings with
geometric goal signals~\cite{xu2023benchmark,pfeiffer2017perception}. Notably,
Wijmans et al.~\cite{wijmans2020ddppo} demonstrate that PPO with depth observations
can train near-perfect PointGoal navigators in Habitat, validating the combination
of PPO and depth sensing we adopt for our low-level controller. Depth-based reactive
navigation has been explored for autonomous mobile robots, where local obstacle
avoidance policies operate at higher frequencies than global planners. These methods
typically use depth sensors or LiDAR to detect immediate obstacles and adjust
trajectories accordingly.

Safety-critical navigation introduces additional constraints beyond goal-reaching. Constrained policy optimization~\cite{achiam2017cpo} provides theoretical frameworks for learning under safety constraints, though most applications focus on continuous control rather than discrete action spaces. Our setting differs as the
controller receives discrete action tokens from a frozen VLM and must respect
that intent while avoiding obstacles, combining intent-following and safety
objectives not addressed in prior reactive control work. The discrete action space and intent-preservation requirement distinguish our approach from both continuous control methods and pure safety-focused policies.

\begin{figure*}[t]
\centering
\includegraphics[width=0.9\textwidth]{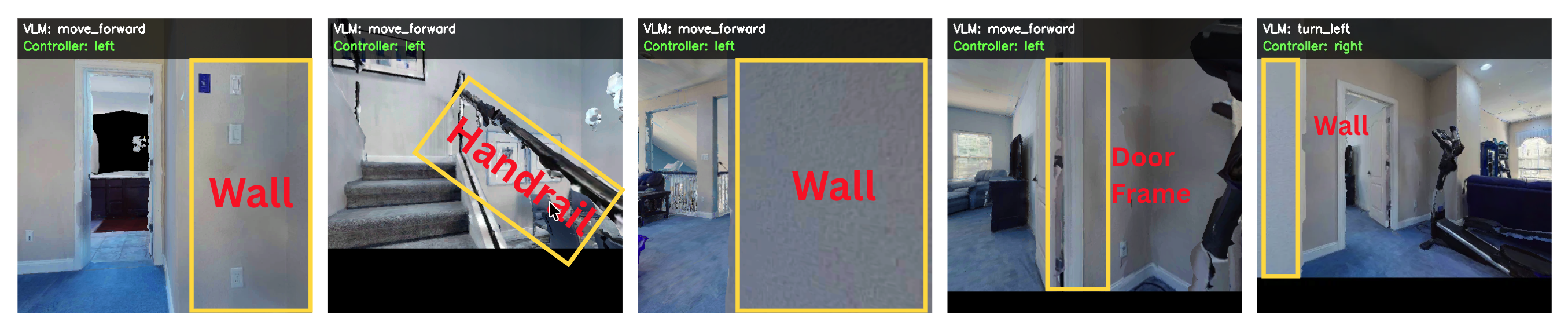}
\caption{Occasions of collision avoidance done by controller in a single trajectory, using the learned PPO controller. The yellow colored overlay is put to highlight the possible obstacle in the frame. VLM command and controller commands are printed on the top bar.}
\label{fig:trajectories}
\end{figure*}
\section{Methodology}
\label{sec:method}

\subsection{Problem Formulation}

We address embodied navigation in indoor environments under natural language
instructions. The agent operates in HM3D scenes~\cite{ramakrishnan2021hm3d} using the Habitat simulator~\cite{savva2019habitat}
and receives instructions such as ``Find the chair in the living room.''

The challenge arises from CoT-based VLN planners' structure.
\fantasyvln{}~\cite{zuo2026fantasyvln}, our frozen high level planner,
predicts five discrete actions per inference call (3--5 seconds on consumer
GPUs) based on RGB observations and instruction context. During this time,
the agent executes buffered actions against the live environment without a 
mechanism to respond to dynamic obstacles that appear during chunk execution.

This creates a planning execution gap as the planner's view is stale by
the time the final buffered action executes. Our goal is to insert a
lightweight learned controller between the frozen VLM planner and simulator
that provides per step reactive obstacle avoidance.

\subsection{System Architecture}

Our system uses a two tier hierarchical design. The high-level planner
(\fantasyvln{}, frozen) reasons about goal semantics and produces discrete
action chunks. The low-level controller (learned via PPO) makes per step
execution decisions based on live depth observations.

At each planner invocation, \fantasyvln{} receives
left, front, and right RGB observations (512$\times$512 each) with a rolling
history of up to 20 prior frames and the instruction. It outputs five action
tokens, (move\_forward, turn\_left, turn\_right, or
stop) which are buffered.

At each simulator step, the controller receives the following. (1) forward facing depth
observation (64$\times$64), (2) current VLM command from the buffer, and (3)
proprioceptive state. It decides whether to execute the VLM command, substitute
a safer action, or issue a stop. The simulator executes the controller's
action as a discrete primitive: "move\_forward" teleports the agent
0.25m forward, "turn\_left" and "turn\_right" rotate 30$^\circ$,
and "stop" terminates the episode.

The controller operates at every discrete simulator step, providing per step
reactive capability within action chunks. This architecture separates concerns.
The VLM owns goal reasoning and semantic understanding, while the controller
owns collision avoidance, preserving the VLM's planning performance while
addressing the execution gap.

\subsection{Low-Level Controller Specification}

\subsubsection{Observation Space}

The controller receives three information components at every step.

Depth image: A 64$\times$64 forward facing depth map, normalised to
[0, 1] by clamping to 10 metres. This balances spatial resolution with network
compactness.

Command intent: A 4-dimensional one hot encoding of the current VLM
command: $\mathtt{forward} = [1,0,0,0]$, $\mathtt{left} = [0,1,0,0]$,
$\mathtt{right} = [0,0,1,0]$, $\mathtt{stop} = [0,0,0,1]$. This tells the
controller what the planner wants, allowing the policy to learn when to honour
versus override based on depth measurement.

Proprioception: A 3 dimensional vector encoding movement state. (1)
linear velocity, 1 if previous step was forward, 0 otherwise (2) angular velocity placeholder (reserved for a future use),(3) normalised livelock counter providing context to
distinguish cautious stopping from livelock.

\subsubsection{Action Space}

The controller outputs a discrete action from
$\mathcal{A}$ = \{forward, left, right, stop, noop\}.
The first four match the VLM's vocabulary. "noop" (No Operation) is controller specific.
it holds position when the VLM's command would cause a collision, providing a
learned depth-conditioned veto over unsafe forward movement.

\subsubsection{Network Architecture}

The policy follows a standard actor critic design with a shared encoder. The
depth image is processed by a 3-layer convolutional encoder with
GroupNorm~\cite{wu2018groupnorm}. Each layer applies 3$\times$3 convolutions
with stride 2, reducing spatial resolution from 64$\times$64 to 8$\times$8
while expanding channels from 1 to 64. The final feature map is flattened and
passed through a linear layer to produce a 128 dimensional depth embedding.

This embedding is concatenated with the 4 dimensional command one hot and
3 dimensional proprioception vector, yielding a 135 dimensional representation.
A fusion MLP with two hidden layers (128 units each, ReLU) processes this
combined feature. The actor head outputs logits over the 5-action space. The
critic head outputs a scalar state-value estimate. The full network contains
144,614 parameters.

\subsection{Reward Function}

The reward function combines four terms as following.

\begin{equation}
r_t = r_{\text{intent}} + r_{\text{intent\_miss}} + r_{\text{collision}} + r_{\text{proximity}}
\end{equation}

Intent following reward ($r_{\text{intent}}) = +2.5$ if the
controller's action matches the VLM command, 0 otherwise. This encourages
honouring the planner's decisions when safe.

Intent miss penalty ($r_{\text{intent\_miss}}) = -0.5$ if the
controller's action diverges from the VLM command, 0 otherwise. Together with
$r_{\text{intent}}$, this widens the intent spread signal, making the
policy more decisive about when to override versus follow the planner.

Collision penalty ($r_{\text{collision}}) = -10.0$ if the simulator
reports a collision, 0 otherwise. Habitat-sim's \texttt{sim.step(action)}
returns a ``collided" flag when the agent's motion would intersect scene
geometry. The simulator handles collision as a hard constraint and position
doesn't update on collision, but the flag fires, allowing reward penalisation.
This penalty is large relative to intent reward, establishing collision
avoidance as the dominant objective.

Proximity shaping ($r_{\text{proximity}}) = -0.1 \times (1 - d_{\text{min}} / 1.0\text{m})$
where $d_{\text{min}}$ is minimum depth in a forward facing cone (central 15\%
of image width). This provides anticipatory signal as obstacles approach, the
penalty increases smoothly. The scale (0.1) is weaker than collision penalty,
ensuring proximity shaping refines approach behaviour without overriding hard
safety.

Section~\ref{sec:ablation} confirms each term's distinct role. Removing
collision penalty causes 96 fold increase in collisions while intent rate
remains unchanged, removing proximity shaping produces an over conservative
policy refusing 71\% of forward commands.

\subsection{Training Procedure}

\subsubsection{Offline Replay Method}

Training follows a two-phase procedure decoupling VLM inference from RL training.

\textbf{Phase 1: Data collection.}
We record 200 episodes using live \fantasyvln{} across HM3D minival scenes.
Each episode starts from a random spawn with a goal instruction. At each step,
the simulator captures (1) 64$\times$64 depth observation, (2) current VLM
command, (3) agent position and heading. These are saved as NumPy archives
(one file per episode). Episodes run for a maximum of 200 steps or until the
VLM issues a ``stop'' command.

\textbf{Phase 2: PPO training.}
Episodes are loaded from disk and replayed. The
controller receives recorded depth and VLM command, predicts an action, and the
simulator executes it. Reward is computed based on the controller's action,
recorded VLM command, and collision flag. The VLM is never invoked during
training. As the command sequences are fixed data, this eliminates 3--5 second VLM
inference overhead, making single GPU training tractable.

\subsubsection{Hyperparameters}

We train with PPO~\cite{schulman2017ppo} using with rollout length 2048 steps, 2
epochs per update, minibatch size 256, learning rate $5 \times 10^{-5}$,
entropy coefficient 0.05, value coefficient 0.25, GAE~\cite{schulman2015gae} $\lambda = 0.95$,
discount $\gamma = 0.99$, PPO clip ratio 0.2. The policy trains for 1400
updates (~2.9 million environment steps) on a single NVIDIA RTX 3090 Ti (24GB
VRAM) in sequential mode.

\subsection{Baseline Controllers}

Scripted controller - A hand crafted rule based policy using
depth threshold logic. At each step, it computes minimum depth in a
forward facing cone (central 15\% of image width). If below 0.4 metres, it
overrides forward commands with ``noop". After 15 consecutive
``noop"s a livelock is triggered. It forces rotation toward the direction with greater
mean depth until the forward cone clears above 1.0 metre or 11 rotations
complete. Turn and stop commands pass through unchanged.

Raw VLM (no controller) - The VLM's commands execute directly with no
interposition or depth checking. This measures \fantasyvln{}'s collision rate
and task completion without a safety mechanism, providing a lower bound on
performance and validating the need for a reactive controller.
\section{Experiments}
\label{sec:experiments}

\subsection{Experimental Setup}

We evaluate on HM3D minival~\cite{ramakrishnan2021hm3d},
Each scene provides diverse layout complexity,
narrow passages, and furniture clutter. Instructions are sampled from the
LH-VLN benchmark~\cite{song2025lhvln} annotation set, covering indoor
navigation goals.
We run 100 episodes with random spawn positions
and instructions balanced across the the scenes. Each episode runs for a
maximum of 200 steps or until the system issues a stop command. The same
spawn positions and instructions are used across all controller variants to
ensure fair comparison.

Training runs on an NVIDIA RTX 3090 Ti (24GB VRAM). Evaluation
and VLM inference run on an NVIDIA L40 (48GB VRAM). The frozen \fantasyvln{}
checkpoint ($\sim$16GB) is loaded from the public HuggingFace repository.

\subsection{Evaluation Metrics}

We report four metrics per controller as following.

\textbf{Collision-free rate.} Percentage of episodes with zero collisions.
A collision occurs when \texttt{sim.step()} returns \texttt{collided=True},
indicating attempted motion into scene geometry.

\textbf{Mean collisions per episode.} Average number of collision events
across all episodes. Quantifies safety when episodes are not completely
collision-free.

\textbf{Stop rate.} Percentage of episodes where the system issues a stop
command before max steps. A proxy for task completion (episodes that reach
maximum steps without stopping indicate that the agent failed to reach a confident
goal state.)

\textbf{Path efficiency.} Mean path length (sum of successful forward step
distances) and forward progress (straight line distance from spawn to final
position).

\textbf{VLM intent rate.} Percentage of simulator steps where the controller's
chosen action matches the VLM command. Measures how often the controller honours
the planner's intent versus overriding or substituting an action.

\subsection{Main Results: Controller Comparison}

Table~\ref{tab:main_results} presents the three way comparison between raw
VLM execution (no controller), the learned PPO controller, and the scripted
baseline across 100 episodes.

\begin{table}[t]
\centering
\caption{Controller comparison on 100 evaluation episodes. PPO achieves the
highest task completion rate and substantially reduces collisions relative to
raw VLM execution. Even though scripted controller shows a higher collision resistance, it's stop rate and intent following rate is substantially low, rendering it incapable for handling VLN tasks.}
\label{tab:main_results}
\small
\begin{tabular}{lccc}
\toprule
\textbf{Metric} & \textbf{Raw VLM} & \textbf{PPO (ours)} & \textbf{Scripted} \\
\midrule
Collision-free (\%)   &  6   & 22   & 66   \\
Collisions (mean)     & 11.94 &  6.25 &  2.35 \\
Stop rate (\%)        & 100  & 99   & 29   \\
Path length (m)       & 3.20 &  4.02 &  2.32 \\
Fwd.\ progress (m)   & 1.93 &  1.80 &  1.62 \\
VLM intent rate (\%) & N/A & 86.6 & 27.5 \\
\bottomrule
\end{tabular}
\end{table}

The PPO controller reduces mean collisions from 11.94 (raw VLM) to 6.25 per episode,
a 47.7\% reduction, while maintaining near-perfect task completion (99\% stop rate)
and a high VLM intent rate of 86.6\%. Although raw VLM achieves a 100\% stop rate,
it does so at the cost of increased collision exposure (only 6\% collision-free episodes). This emphasizes the requirement of a secondary safety controller.

The scripted baseline records the highest collision-free rate (66\%), but
this figure must be interpreted carefully in the context of a VLN task.
Its safety is not achieved through intelligent navigation but through
overrides. With a VLM intent rate of only 27.5\%, the scripted
controller overrides nearly three-quarters of all planner commands,
replacing forward motion with repeated ``noop" holds and recovery rotations.
The consequence is structural navigation failure, with only 29\% of
episodes reaching a valid goal state. Collision avoidance is a necessary
but not sufficient condition for useful navigation. At the degenerate
extreme, a controller issuing only ``noop" commands would achieve 100\%
collision-free episodes with 0\% task completion, and the scripted
baseline approaches this extreme. The scripted controller therefore cannot
serve as a viable safety mechanism for goal-oriented VLN systems, since
it sacrifices the very objective it is meant to protect.

PPO optimises the joint objective that VLN requires. It reduces mean
collisions by 47.7\% relative to raw VLM execution (11.94 $\to$ 6.25
per episode) while maintaining 99\% task completion and 86.6\% VLM
intent rate, demonstrating that safety and task success are not in
inherent conflict.

\textbf{Comparison with related work.}
No prior VLN method reports collision-free rate on HM3D under the same
evaluation protocol, making direct numerical comparison with published
systems impossible. Standard VLN benchmarks report Success Rate (SR),
Success weighted by Path Length (SPL), and Navigation Error (NE), which
measure goal-reaching ability but do not quantify per-step collision
exposure during chunk execution. The planning-execution gap we target
is structurally absent from those benchmarks because they assume
instantaneous or oracle-executed actions. The two most closely related
works differ in task definition in ways that preclude metric transfer.
Wijmans et al.~\cite{wijmans2020ddppo} show that PPO with depth
observations achieves near-perfect PointGoal success in Habitat,
validating the PPO-plus-depth paradigm we adopt, but their controller
operates with a geometric goal signal rather than VLM command intent
and is not evaluated under collision-free rate. NaVILA~\cite{cheng2024navila},
the most architecturally similar work, couples a VLM planner with a
low-level locomotion controller for legged robots evaluated on physical
hardware. It does not override unsafe commands and reports locomotion
metrics incomparable to our collision-free rate. Given the absence of
a shared benchmark, the meaningful baseline in our setting is the
internal three-way comparison: the learned PPO controller versus raw
VLM execution (no safety layer) and a scripted depth-threshold
baseline operating on identical episodes. This comparison isolates the
contribution of learned reactive control under a consistent evaluation
protocol.

\subsection{Ablation Study: Reward Term Contributions}
\label{sec:ablation}
To validate the reward function design, we train four policy variants with
different reward terms removed. Each variant is trained from scratch with
identical hyperparameters to 1000 updates (around 2M steps). Table~\ref{tab:ablation}
reports final performance averaged over the last 50 updates.

\begin{table}[t]
\centering
\caption{Reward ablation results. Removing the collision penalty causes a
96-fold increase in collisions while intent rate remains unchanged, confirming
it is the load-bearing safety term.}
\label{tab:ablation}
\small
\begin{tabular}{lcccc}
\toprule
\textbf{Metric} & \textbf{Full} & \textbf{No Coll.} & \textbf{No Prox.} & \textbf{Intent} \\
                & \textbf{Reward} & ($r_{\text{coll}}=0$) & ($r_{\text{prox}}=0$) & \textbf{Only} \\
\midrule
Collisions (mean) & 0.82  & 78.87 & 0.11  & 84.98  \\
Intent rate       & 0.805 & 0.615 & 0.288 & 0.570  \\
Entropy           & 0.472 & 0.978 & 0.866 & 1.037  \\
Ep.\ return (mean) & +106.7 & +110.4 & +56.3 & +113.8 \\
\bottomrule
\end{tabular}
\end{table}

The ablation confirms both reward terms are necessary. Removing the collision
penalty causes a 96-fold increase in collisions (0.82 $\to$ 78.87) while intent
rate remains unchanged (0.605 $\to$ 0.615), demonstrating it is the
load bearing safety term. Removing only proximity shaping produces an
over conservative policy that refuses 71\% of forward commands (intent rate
drops to 0.288), as the agent discovers it can minimise proximity penalty by
issuing ``noop" continuously, a form of reward hacking. The full reward
achieves the best balance with low collision rate (0.82), reasonable
intent-following (0.605), and lowest policy entropy (0.472), indicating a
committed, deterministic decision boundary between safe and unsafe actions.

\subsection{Qualitative Analysis}

Figure~\ref{fig:trajectories} shows examples of collision avoidance decisions made on a single trajectory. In each case, PPO controller overrides the VLM command, considering the depth information and leads to the prevention of future collision steps.

\subsection{Limitations.} The current system addresses static obstacles only.
Pedestrians, opening doors, or moving furniture would require online
replanning or dynamic obstacle prediction, which the frozen VLM cannot
provide.

A structural side-effect of the offline replay regime is trajectory
divergence, where controller overrides shift the agent's actual position
away from where the recorded depth observations assumed it to be. This
discrepancy is bounded by two properties of our setting. The discrete
action space caps each override's positional deviation at 0.25~m, and at
an 86.6\% intent rate overrides are sparse and isolated rather than
sustained. The strong empirical performance of the offline-trained policy
serves as indirect evidence that this does not critically degrade the
training signal. A principled remedy for future work would be a short online
fine-tuning phase of approximately 300 PPO updates with live \fantasyvln{}
inference, regularised by a KL penalty anchoring the fine-tuned policy
to the offline-trained reference to preserve learned safety behavior.

Finally, scaling the 200-episode training set to thousands of scenes
would likely improve generalisation across held-out environments.

\section{Conclusion}
\label{sec:conclusion}

We presented a hierarchical architecture for vision-language navigation that
addresses the planning-execution gap in modern Discrete VLN systems. By
inserting a learned low-level controller between a frozen VLM planner and the
simulator, we enable per-step reactive obstacle avoidance without modifying
the high-level planner's strong goal reasoning capabilities.


Future work should address dynamic obstacles, incorporate semantic
understanding for distinguishing movable objects, and scale training to
thousands of scenes. The modular design allows the controller to be retrained
or swapped without affecting the frozen planner, enabling iterative
improvement as VLN planners continue to advance.


\bibliographystyle{IEEEtran}
\bibliography{references}

\end{document}